%% file: arxiv.tex
\documentclass[10pt,twocolumn,letterpaper]{article}

\usepackage{cvpr}              
\usepackage{booktabs}
\usepackage{multirow}
\usepackage[table]{xcolor}
\usepackage[utf8]{inputenc}
\usepackage{cuted}
\usepackage{array}
\usepackage{bm}
\usepackage{caption}
\input{preamble}
\usepackage{colortbl}
\usepackage{comment}
\usepackage{pifont}
\usepackage{pifont}
\newcommand{\cmark}{\textcolor{green!60!black}{\ding{51}}}
\newcommand{\xmark}{\textcolor{red!70!black}{\ding{55}}}
\definecolor{cvprblue}{rgb}{0.21,0.49,0.74}
\usepackage[pagebackref,breaklinks,colorlinks,allcolors=cvprblue]{hyperref}
\usepackage{cuted}

\definecolor{gainbg}{RGB}{229,245,235}
\definecolor{lossbg}{RGB}{252,234,233}

\newcommand{\gain}[1]{\cellcolor{gainbg}#1}
\newcommand{\loss}[1]{\cellcolor{lossbg}#1}

\def\confName{CVPR}
\def\confYear{2027}
\usepackage{capt-of}
\title{PrimateBench: A Multi-Species Video Benchmark \\for Fine-Grained Primate Behavior Understanding }
\author{
\large
Risa Shinoda$^{1,*}$ \thinspace
Yumi Yamanashi$^{2,*}$ \thinspace
Nakamasa Inoue$^3$ \thinspace
Nobuaki Yoshida$^{4,5}$ \thinspace
Satoshi Hirata$^4$ \thinspace
Yoichi Sato$^1$
\\[0.3em]
\normalsize{
$^1$The University of Tokyo \quad
$^2$Kyoto City Zoo \quad
$^3$Institute of Science Tokyo
}\\
\normalsize{
$^4$Kyoto University \quad
$^5$ASTEM RI/KYOTO
}\\[0.1em]
\small{$^*$Equal contribution.}
}

\begin{document}
\maketitle

\setlength{\stripsep}{0pt}
\begin{strip}
\centering
\vspace{-30pt}
\includegraphics[width=\textwidth]{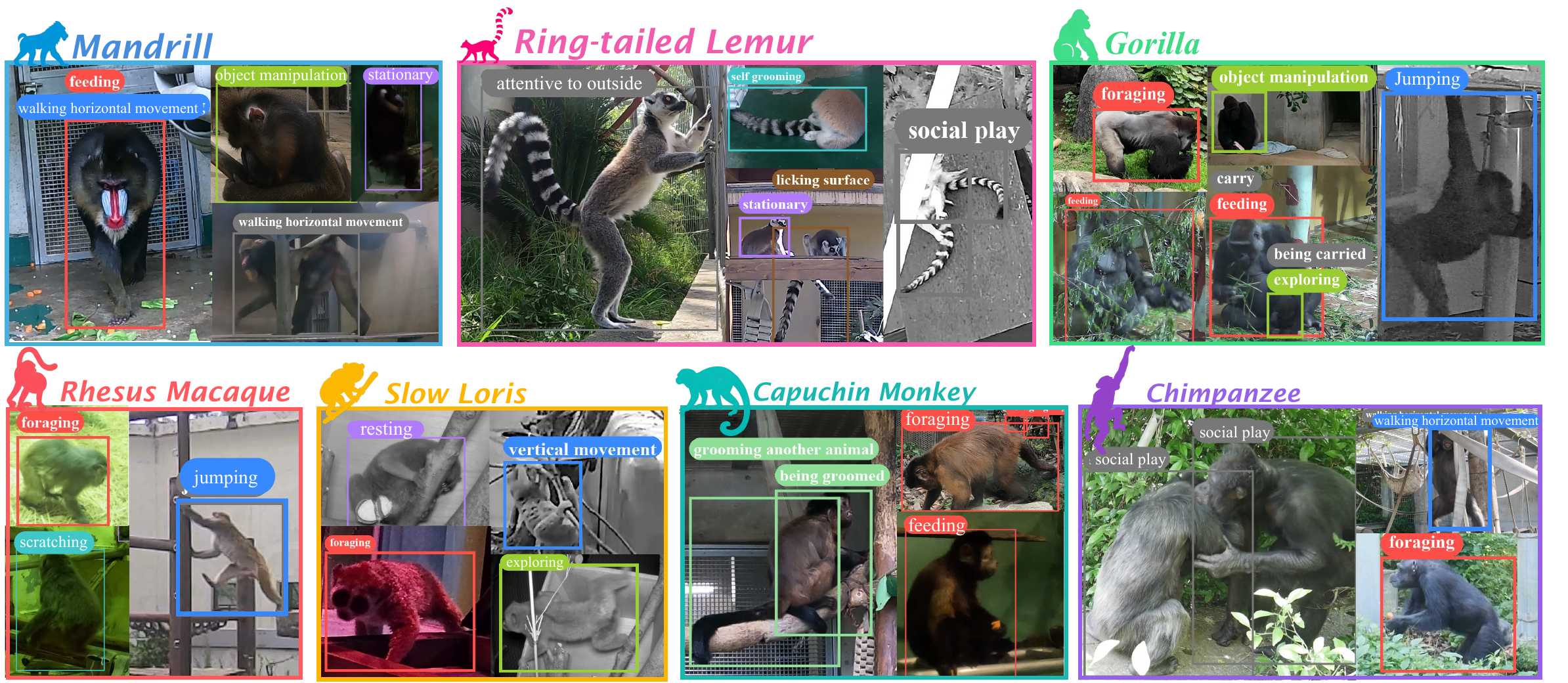}
\vspace{-10pt}
\captionof{figure}{PrimateBench provides fine-grained,
multi-label behavior annotations across seven primate
species, capturing diverse behaviors. PrimateBench
contains dense individual-level spatial and temporal
annotations spanning over 10 hours of video, 1.16
million bounding boxes. Our dataset comprises 39
fine-grained behavior categories annotated under
the supervision of primate researchers.}
\vspace{5pt}
\end{strip}

\input{sec/0_abstract}  
\input{sec/1_intro}

\input{sec/2_relatedwork}
\input{sec/3_traindata}

\input{sec/5_experiments}

\input{sec/6_discussion}

\input{sec/7_conclusion}
{
    \small
    \bibliographystyle{ieeenat_fullname}
    \bibliography{main}
}

\input{sec/X_suppl}

\end{document}

%% file: preamble.tex
\usepackage{cuted} 

\usepackage{currfile} 

\usepackage{caption} 



%% file: sec/0_abstract.tex
\begin{abstract} 
Primate studies are important for understanding cognitive evolution. Studying their complex behavior is time-consuming; therefore, automating their behavior understanding is an emerging need. Yet existing primate behavior benchmarks often focus on a single species, making it difficult to evaluate whether visual models learn behavior representations that generalize across species.
Here, we introduce PrimateBench, a large-scale video benchmark for fine-grained behavior understanding across seven primate species: rhesus macaques, slow lorises, capuchins, gorillas, mandrills, ring-tailed lemurs, and chimpanzees. PrimateBench contains dense individual-level spatial and temporal annotations with bounding boxes, tracking, and 39 action categories annotated by primate researchers. The dataset contains over 10 hours of video, 1.16 million bounding boxes, and 7,803 behavior segments. The benchmark captures a long-tailed behavioral vocabulary, including locomotion, feeding, social interaction, self-directed behavior, and species-specific behaviors, while preserving naturally co-occurring behaviors through multi-label annotations.
We establish benchmarks for primate detection, multi-animal tracking, multi-label behavior classification, and spatiotemporal behavior detection, and further study cross-species generalization on shared behaviors. Transfer from a single source species is asymmetric and behavior-dependent. In contrast, a model trained on six species matches, on average, species-specific training on the held-out species, and joint training on all seven species improves fine-grained mAP by 5.6 points, demonstrating the benefits of multi-species training. PrimateBench supports fine-grained, generalizable primate behavior understanding across diverse species and environments.
\mbox{Project page:} \url{https://dahlian00.github.io/PrimateBenchPage/}
\end{abstract}
\vspace{-2em}

%% file: sec/1_intro.tex
\section{Introduction}
\label{sec:intro}
Non-human primates have long been studied to understand the evolution of cognition, communication, and social behavior, because of their close evolutionary relationship with humans~\cite{doi:10.1126/science.1146282,doi:10.1126/science.1145463}. Their behavioral repertoires are highly diverse, ranging from locomotion and feeding to complex social interactions, which makes systematic behavioral observation essential for primate research~\cite{doi:10.1126/science.1088580,Altmann1974ObservationalSO,cultures}. Studying these behaviors also requires identifying and tracking multiple individuals over time. Such observations remain highly labor-intensive: trained researchers must inspect long video recordings, distinguish fine-grained behaviors, and track multiple animals that may interact or perform different behaviors simultaneously.

Recent computer vision datasets have substantially advanced understanding of animal behavior, enabling the recognition and analysis of diverse behaviors from video~\cite{Chen_2023_CVPR, Ng_2022_CVPR, Gabeff_2025_CVPR}. Primate behavior understanding has also benefited from datasets supporting fine-grained action recognition and individual-level spatiotemporal analysis~\cite{fuchs2024chimpbehave, ma2023chimpact, brookes2024panaf20k, braszczok2026panafsbrdatasetsocialbehaviour}. More recently, large-scale multi-species video collections have expanded the scope of primate behavior understanding~\cite{mueller2026privi}.

However, primate behavior understanding datasets with detailed individual-level localization and fine-grained behavior annotations remain largely concentrated on a few primate species, particularly chimpanzees and gorillas, despite the rich behavioral repertoires observed across other primates.
Furthermore, existing datasets employ different ethograms, making systematic comparisons of behaviors across species difficult. Importantly, no single species captures the full diversity of primate behaviors. For example, ring-tailed lemurs exhibit sunbathing behavior, which is not typically represented in great ape behavioral datasets. These limitations highlight the need for a multi-species benchmark that captures both shared and species-specific behaviors under a consistent annotation framework.

To address these limitations, we introduce \textbf{PrimateBench}, a multi-species benchmark for fine-grained primate behavior understanding. PrimateBench contains densely annotated video from seven primate species spanning different body sizes, evolutionary lineages, and behavioral repertoires: rhesus macaques, slow lorises, capuchins, gorillas, mandrills, ring-tailed lemurs, and chimpanzees. In addition to commonly studied great apes, the benchmark includes species for which detailed computer vision behavior resources remain comparatively scarce, including slow lorises, mandrills, and ring-tailed lemurs. All annotations follow a unified framework with species-specific ethograms defined and reviewed by primate researchers. Each visible individual is spatially localized and associated with temporally dense, multi-label behavior annotations, enabling analysis of both individual and social behavior.
The collected videos span approximately ten years and multiple recording environments, with at least three recording sites per species. In total, PrimateBench covers seven species across 32 recording sites, with 1.16 million bounding-box annotations and 39 fine-grained behavioral categories. Rather than treating each species as an isolated dataset, we establish a common evaluation framework for primate detection, multi-animal tracking, multi-label behavior classification, and spatiotemporal behavior detection, and we also study how behavioral representations transfer across species.

Using this benchmark, we systematically evaluate modern object detection, tracking, and video recognition models across species. Our experiments reveal substantial variation in recognition difficulty across species. Transfer from a single source species is asymmetric and differs markedly across behavioral groups, such as locomotion, feeding, and social interaction. Training on multiple species shows promising generalization: a leave-one-species-out model performs on par, on average, with a model trained on the held-out species itself, and joint training improves six of seven species. These findings suggest that multi-species data is a practical route toward general-purpose primate behavior models. We hope that PrimateBench provides a common foundation for studying fine-grained, and generalizable primate behavior understanding.

Our contributions are threefold:
\begin{itemize}
\item We introduce PrimateBench, a large-scale, multi-species benchmark containing dense individual-level spatial and temporal behavior annotations across seven primate species and a broad fine-grained behavioral vocabulary.

\item We formulate primate behavior understanding through four complementary tasks: primate detection, multi-animal tracking, multi-label individual-level behavior classification, and spatiotemporal behavior detection, preserving naturally co-occurring behaviors rather than reducing them to mutually exclusive action classes.

\item We systematically evaluate modern detection, tracking, and video recognition models and analyze cross-species generalization. Our findings show that single-source transfer is highly asymmetric and behavior-dependent, whereas multi-species training generalizes to unseen species and improves in-domain recognition.
\end{itemize}

%% file: sec/2_relatedwork.tex
\section{Related Work}
\label{sec:related_work}

\paragraph{Animal behavior understanding.}
Recent video datasets have substantially advanced automated animal behavior understanding.
Animal Kingdom~\cite{Ng_2022_CVPR} provides broad taxonomic coverage across hundreds of animal species and a large action vocabulary, while MammalNet~\cite{Chen_2023_CVPR} focuses on mammalian behavior recognition at larger video scale using a shared set of behavior categories.
MammAlps~\cite{Gabeff_2025_CVPR} narrows the species scope while providing denser individual-level localization and more detailed behavior annotations.
More recently, EthoCLIP~\cite{Jing_2026_CVPR} explores
ontology-guided video-language pretraining across
diverse animal species by aligning behavioral
categories within a shared semantic framework.
However, its focus is on behavior representation
learning rather than dense individual-level
spatiotemporal annotations.
PrimateBench addresses this gap within primates by combining broad species coverage with dense individual-level and multi-label behavior annotations under a common framework.

\input{tables/related}

\paragraph{Primate video datasets.}
Non-human primates have received increasing attention because of their rich behavioral repertoires and complex social interactions.
ChimpBehave~\cite{fuchs2024chimpbehave} provides over two hours of chimpanzee video annotated with eight behavior categories, while ChimpACT~\cite{ma2023chimpact} offers substantially richer individual-level annotations, including detection, identification, pose, and 23 fine-grained spatiotemporal behavior categories.
PanAf20K~\cite{brookes2024panaf20k} provides large-scale camera-trap footage of wild chimpanzees and gorillas with more than seven million frames, whereas PanAf500 focuses on individual-level behavior analysis with bounding-box and behavior annotations.
More recent work such as PanAf-SBR~\cite{braszczok2026panafsbrdatasetsocialbehaviour} further extends great-ape video understanding toward social behavior recognition.
BaboonLand~\cite{duporge2024baboonland} provides aerial video of wild olive baboons with dense multi-individual tracking and behavior annotations, offering a complementary perspective on group-level behavior analysis.
PriVi~\cite{mueller2026privi} broadens species coverage and investigates large-scale self-supervised primate video representation learning across multiple species.

Despite this progress, detailed individual-level behavior benchmarks remain concentrated on a relatively small subset of primates, particularly chimpanzees and gorillas.
PrimateBench broadens this setting to seven primate species
under a unified annotation framework with species-specific ethograms,
with spatial localization, temporal multi-label behavior annotations,
and support for detection, tracking, behavior classification,
spatiotemporal behavior detection, and cross-species transfer analysis.
In Table~\ref{tab:dataset_comparison}, we show statistics for other datasets and our dataset.

\input{figures/location_primate}

%% file: tables/related.tex
\begin{table}[t]
\centering
\caption{\textbf{Comparison with representative animal behavior video datasets.} Sp.: number of species; Dur.: duration in minutes;
Cls.: behavior classes; M-label: multi-label behavior annotation.}
\label{tab:dataset_comparison}
\scriptsize
\setlength{\tabcolsep}{2.0pt}
\vspace{-8pt}
\renewcommand{\arraystretch}{1.05}

\begin{tabular}{@{}lrrrrcc@{}}
\toprule
Dataset & Sp. & Dur. & Boxes & Cls. & Track & M-label \\
\midrule






ChimpACT
& 1 & 107 & 56,324 & 23 & \cmark & \cmark \\

PanAf500
& 2 & 125 & 201,430 & 9 & \cmark & \xmark \\

BaboonLand
& 1 & 1,200 & 2,063,225 & 12 & \cmark & \xmark \\

ChimpBehave
& 1 & 140 & 193,372 & 8 & \xmark & \xmark \\

PriVi
& $\geq 7$ & 25,440 & -- & -- & \xmark & \xmark \\

\midrule

\textbf{PrimateBench}
& \textbf{7}
& \textbf{610.5}
& \textbf{1,162,080}
& \textbf{39}
& \cmark
& \cmark \\

\bottomrule
\end{tabular}
\vspace{-10pt}
\end{table}

%% file: figures/location_primate.tex
\begin{figure}
\centering
\includegraphics[width=\linewidth]{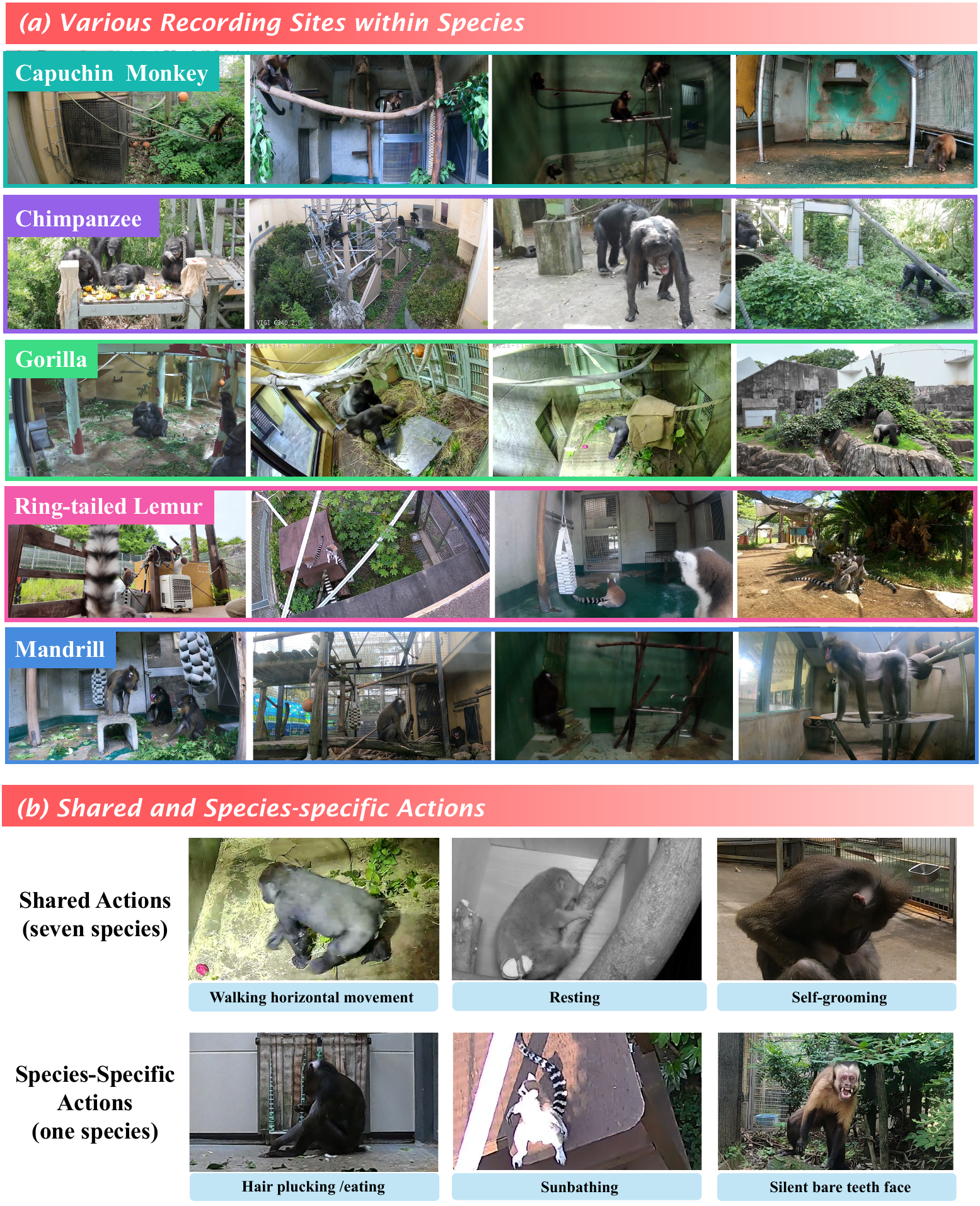}
\caption{
\textbf{Diversity of recording environments and behaviors in PrimateBench.}
(a) Examples of recording sites for five primate species, illustrating variations in recording environments within each species.
(b) Examples of behaviors shared across all seven species and species-specific behaviors observed in only one species.
}
\vspace{-10pt}
\label{fig:location}
\end{figure}

%% file: sec/3_traindata.tex
\section{PrimateBench}
\label{sec:dataset}

We introduce PrimateBench, a multi-species primate video dataset featuring individual-level bounding boxes and fine-grained behavioral annotations curated by animal behavior researchers. In this section, we describe the data collection and annotation procedures.

\input{figures/behavior_counts}
\input{figures/stats_frames_duration}

\subsection{Dataset Collection}
\label{sec:collection}
\noindent\textbf{Recording}
We collect primate videos from four zoos and one sanctuary to capture various behaviors and environments. The recordings cover a wide range of settings, from enclosed habitats to spacious, naturalistic environments. In total, the dataset includes 32 recording sites, including multiple viewpoints within some enclosures.
Sites contributing less than five minutes of footage are grouped into an ``Others'' category for each species, so the actual number of recording sites is larger. Examples are shown in Fig.~\ref{fig:location}.

We use GoPro cameras for newly collected footage and supplement these recordings with videos from existing surveillance cameras. Most cameras are mounted in fixed positions, while a small portion of the footage is captured with handheld cameras, with slight viewpoint changes. All videos are standardized to 15 frames per second (FPS). The videos are predominantly recorded at 1920×1080 resolution, with some higher-resolution recordings reaching 5312×2988.
We manually select video segments from newly collected and surveillance footage to ensure coverage of a diverse range of behaviors.

\noindent\textbf{Bounding Boxes and Tracking.}
We employ professional annotators to manually annotate bounding boxes and assign tracking IDs to individual primates. 
All bounding boxes are manually drawn by annotators, ensuring accurate coverage of the entire body, including distinctive structures such as long tails that can easily be overlooked.
Tracking IDs are assigned within each video rather than across videos, as distinguishing individual primates can be challenging even for experienced animal caretakers.

\subsection{Individual-level Spatiotemporal Annotation}
\label{sec:annotation}

\noindent\textbf{Species-specific Ethograms.}
We develop species-specific ethograms for seven primate species (chimpanzees, gorillas, mandrills, rhesus macaques, lemurs, capuchins, and slow lorises) through discussions between primate researchers and computer vision researchers. Although chimpanzees and gorillas have been studied in previous behavioral datasets, we include them to establish a consistent annotation protocol across all seven species. 
We use consistent behavior definitions across species while allowing each species to have its own behavioral repertoire. Shared behaviors retain the same definitions across species, enabling cross-species comparisons and generalization analysis. Of the 39 fine-grained behaviors, 13 are shared across all seven species. For coarse-grained evaluation, fine-grained behaviors are mapped to broader behavioral categories within each species' ethogram. 

\noindent\textbf{Behavior Annotations.}
We establish a hierarchical annotation and quality
control process supervised by a lead primate researcher
for each species.
Initial annotations are performed by professional annotators
or research annotators specializing in primate behavior
or animal image analysis.
Annotations are subsequently reviewed by research
annotators or directly by the lead researcher.
While straightforward behaviors, such as walking,
resting, and feeding, can be finalized by trained
research annotators, complex or ambiguous behaviors
are reviewed and corrected by the lead researcher.
Research annotators also consult the lead researcher
whenever behavioral judgments are uncertain.
This process ensures expert oversight of challenging
behavioral annotations while maintaining consistent
annotation standards across species.
Examples of individual-level spatiotemporal behavior annotations are shown in Fig.~\ref{fig:annotation_examples}.

\input{figures/data_ex}
\noindent\textbf{Dataset Statistics.}
PrimateBench contains 542 annotated video clips collected between 2015 and 2026, reflecting a long-term data collection effort across multiple primate species and recording environments.
The distribution of fine-grained behavior segments is highly long-tailed (Fig.~\ref{fig:dataset_stats}).
Common behaviors such as horizontal walking, stationary behavior, feeding, and vertical movement occur frequently, while many social or species-specific behaviors appear substantially less often.
Together, these statistics illustrate both the scale and the behavioral diversity of PrimateBench, as well as the substantial imbalance and temporal heterogeneity that make fine-grained primate behavior understanding challenging.

At the species level, PrimateBench provides dense frame-level annotations across all seven species (Fig.~\ref{fig:ab_stats}~(a)).
The dataset also exhibits considerable variation in the temporal duration of different behavior groups (Fig.~\ref{fig:ab_stats}~(b)).
This variation highlights the heterogeneous temporal structure of primate behavior, ranging from brief movements and interactions to sustained social and feeding activities.

%% file: figures/behavior_counts.tex
\begin{figure*}
\centering
\includegraphics[width=\linewidth]{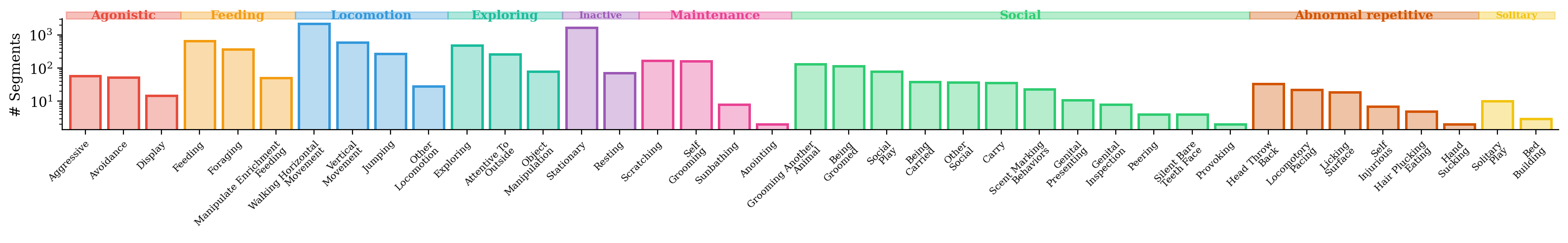}
\caption{
 \textbf{Number of annotated segments for each fine-grained behavior, grouped by higher-level behavioral category.}
The segment distribution is strongly long-tailed, with a small number of frequently observed behaviors and many rare behaviors.
}
\label{fig:dataset_stats}
\end{figure*}

%% file: figures/stats_frames_duration.tex
\begin{figure}
\centering
\includegraphics[width=\linewidth]{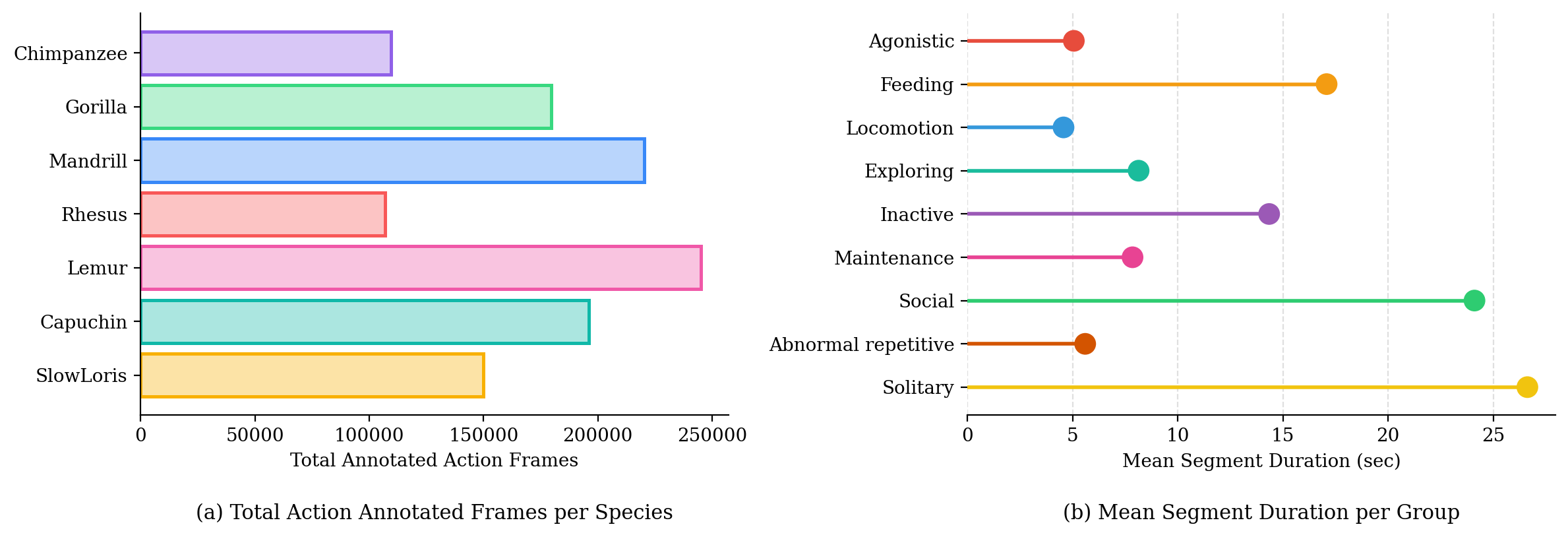}
\caption{
 \textbf{Dataset statistics of PrimateBench.}
(a) Total number of action-annotated frames for each primate species.
(b) Mean duration of annotated behavior segments for each coarse behavioral category.
}\vspace{-8pt}
\label{fig:ab_stats}
\end{figure}

%% file: figures/data_ex.tex
\begin{figure*}
\centering
\includegraphics[width=\linewidth]{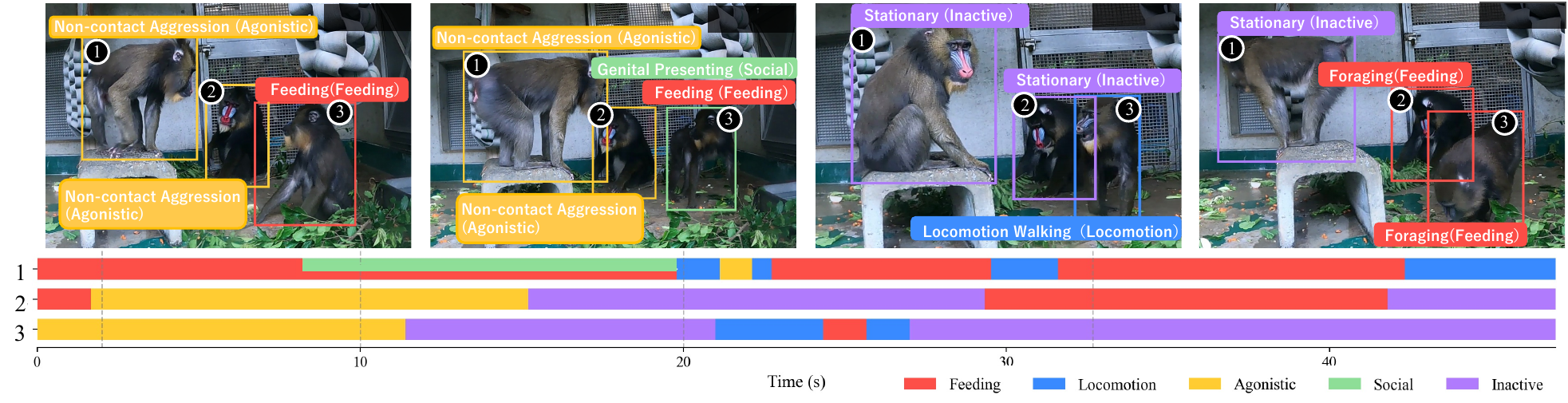}
\vspace{-10pt}
\caption{
 \textbf{Examples of individual-level spatiotemporal behavior annotations in PrimateBench.}
Each visible individual is assigned a bounding box and temporally dense multi-label behavior annotations.
Fine-grained behaviors are shown together with their corresponding coarse behavioral categories.
}
\label{fig:annotation_examples}

\end{figure*}

%% file: sec/5_experiments.tex
\section{Experiments}
\label{sec:experiments}

\begin{table*}[t]
\centering
\caption{
 \textbf{Primate detection performance on the PrimateBench test set.}
We report mAP@0.5, recall@0.5, and mean IoU (\%) for each species.
Best results for each metric and species are shown in bold.
}
\vspace{-5pt}
\label{tab:primate_detection}
\resizebox{\textwidth}{!}{
\begin{tabular}{l*{8}{ccc}}
\toprule
& \multicolumn{3}{c}{Rhesus}
& \multicolumn{3}{c}{Slow Loris}
& \multicolumn{3}{c}{Capuchin}
& \multicolumn{3}{c}{Gorilla}
& \multicolumn{3}{c}{Mandrill}
& \multicolumn{3}{c}{Lemur}
& \multicolumn{3}{c}{Chimpanzee}
& \multicolumn{3}{c}{Avg.} \\
\cmidrule(lr){2-4}
\cmidrule(lr){5-7}
\cmidrule(lr){8-10}
\cmidrule(lr){11-13}
\cmidrule(lr){14-16}
\cmidrule(lr){17-19}
\cmidrule(lr){20-22}
\cmidrule(lr){23-25}

Method
& AP & Rec. & IoU
& AP & Rec. & IoU
& AP & Rec. & IoU
& AP & Rec. & IoU
& AP & Rec. & IoU
& AP & Rec. & IoU
& AP & Rec. & IoU
& AP & Rec. & IoU \\
\midrule

Faster R-CNN
& 89.2 & 90.5 & \textbf{79.2}
& 64.2 & 66.3 & \textbf{83.3}
& 72.8 & 76.4 & \textbf{80.4}
& \textbf{76.2} & 77.0 & \textbf{86.9}
& 89.3 & 91.2 & \textbf{86.3}
& \textbf{75.9} & 81.7 & \textbf{78.7}
& 75.8 & 91.3 & 78.8
& \textbf{77.6} & 82.1 & \textbf{81.9} \\

YOLO26s
& 86.4 & 91.3 & 78.6
& 63.2 & 71.6 & 81.2
& 67.0 & 76.9 & 79.5
& 73.3 & 77.1 & 84.5
& \textbf{91.4} & 94.8 & 86.0
& 75.3 & 86.4 & 77.4
& 70.8 & 91.9 & 77.0
& 75.3 & 84.3 & 80.6 \\

RT-DETR
& \textbf{89.9} & \textbf{96.5} & 78.1
& 64.8 & 75.5 & 81.1
& 70.5 & \textbf{88.1} & 77.4
& 71.5 & 83.0 & 83.8
& 90.4 & 96.4 & 85.7
& 74.1 & \textbf{93.9} & 77.1
& 74.2 & \textbf{98.4} & 76.8
& 76.5 & 90.3 & 80.0 \\

Deformable DETR
& 84.9 & 92.6 & 77.2
& \textbf{72.6} & \textbf{90.8} & 77.8
& \textbf{74.1} & 87.3 & 78.2
& 74.3 & \textbf{84.9} & 84.0
& 86.7 & \textbf{97.4} & 84.9
& 73.5 & 90.0 & 77.1
& \textbf{76.9} & 95.1 & \textbf{80.5}
& 77.6 & \textbf{91.2} & 80.0 \\

YOLOX-S
& 89.0 & 91.6 & 77.2
& 63.8 & 70.9 & 80.4
& 65.1 & 72.4 & 79.1
& 66.5 & 77.8 & 80.9
& 85.7 & 90.2 & 84.4
& 61.8 & 74.6 & 76.3
& 70.5 & 84.4 & 77.1
& 71.8 & 80.3 & 79.3 \\

\bottomrule
\end{tabular}
}
\end{table*}

\begin{table*}[t]
\centering
\caption{
 \textbf{Multi-animal tracking performance on the PrimateBench test set.}
All trackers use the same Deformable DETR detections.
We report HOTA, AssA, IDF1, and MOTA (\%).
Best results for each metric and species are shown in bold.
}
\vspace{-5pt}
\label{tab:tracking}

\fontsize{7.5pt}{8.2pt}\selectfont
\setlength{\tabcolsep}{1.5pt}

\resizebox{\textwidth}{!}{
\begin{tabular}{l*{8}{cccc}}
\toprule
& \multicolumn{4}{c}{Rhesus}
& \multicolumn{4}{c}{Slow Loris}
& \multicolumn{4}{c}{Capuchin}
& \multicolumn{4}{c}{Gorilla}
& \multicolumn{4}{c}{Mandrill}
& \multicolumn{4}{c}{Lemur}
& \multicolumn{4}{c}{Chimpanzee}
& \multicolumn{4}{c}{Avg.} \\
\cmidrule(lr){2-5}
\cmidrule(lr){6-9}
\cmidrule(lr){10-13}
\cmidrule(lr){14-17}
\cmidrule(lr){18-21}
\cmidrule(lr){22-25}
\cmidrule(lr){26-29}
\cmidrule(lr){30-33}

Method
& HOTA & AssA & IDF1 & MOTA
& HOTA & AssA & IDF1 & MOTA
& HOTA & AssA & IDF1 & MOTA
& HOTA & AssA & IDF1 & MOTA
& HOTA & AssA & IDF1 & MOTA
& HOTA & AssA & IDF1 & MOTA
& HOTA & AssA & IDF1 & MOTA
& HOTA & AssA & IDF1 & MOTA \\
\midrule

SORT
& 60.63 & 64.62 & 73.68 & 70.29
& 55.56 & 58.07 & 57.62 & \textbf{62.46}
& 47.61 & 44.89 & 55.72 & 57.45
& 52.76 & 45.54 & 54.70 & 72.30
& 52.65 & 52.33 & 55.14 & \textbf{54.17}
& 37.28 & 33.35 & 42.18 & 44.15
& 35.28 & 30.13 & 36.90 & 50.76
& 48.82 & 46.99 & 53.71 & \textbf{58.80} \\

ByteTrack
& \textbf{62.45} & \textbf{67.45} & \textbf{78.44} & \textbf{72.02}
& 54.41 & 57.71 & 57.12 & 56.77
& \textbf{52.26} & \textbf{53.90} & \textbf{64.64} & 56.22
& \textbf{60.63} & \textbf{59.61} & \textbf{68.79} & \textbf{73.11}
& \textbf{56.37} & \textbf{62.78} & \textbf{62.31} & 47.34
& \textbf{42.74} & \textbf{43.24} & \textbf{47.87} & 41.38
& \textbf{40.57} & \textbf{35.56} & \textbf{45.44} & \textbf{56.82}
& \textbf{52.78} & \textbf{54.32} & \textbf{60.66} & 57.67 \\

OC-SORT
& 60.34 & 63.91 & 75.35 & 69.81
& 53.98 & 54.89 & 56.07 & 62.45
& 50.09 & 48.71 & 58.04 & \textbf{57.53}
& 54.73 & 48.59 & 57.93 & 72.22
& 54.52 & 55.44 & 57.78 & 53.99
& 37.19 & 32.87 & 40.75 & \textbf{44.22}
& 36.41 & 32.13 & 39.71 & 50.48
& 49.61 & 48.08 & 55.09 & 58.67 \\

DeepSORT
& 59.18 & 61.95 & 74.36 & 69.52
& \textbf{57.68} & \textbf{62.89} & \textbf{64.38} & 62.30
& 44.14 & 40.42 & 51.53 & 55.40
& 57.46 & 54.27 & 64.66 & 71.70
& 52.74 & 54.27 & 56.79 & 53.56
& 35.94 & 32.21 & 40.95 & 42.82
& 33.48 & 28.06 & 37.99 & 49.77
& 48.66 & 47.72 & 55.81 & 57.87 \\

\bottomrule
\end{tabular}
}
\end{table*}

\begin{table*}[t]
\centering
\caption{
\textbf{Multi-label behavior classification on PrimateBench.}
We report fine-grained and coarse-grained mAP (\%) for each species.
Best results within each training setting are highlighted in bold.
}
\vspace{-5pt}
\label{tab:classification}
\resizebox{\textwidth}{!}{
\begin{tabular}{l*{8}{cc}}
\toprule
& \multicolumn{2}{c}{Rhesus}
& \multicolumn{2}{c}{Slow Loris}
& \multicolumn{2}{c}{Capuchin}
& \multicolumn{2}{c}{Gorilla}
& \multicolumn{2}{c}{Mandrill}
& \multicolumn{2}{c}{Lemur}
& \multicolumn{2}{c}{Chimpanzee}
& \multicolumn{2}{c}{Avg.} \\
\cmidrule(lr){2-3}
\cmidrule(lr){4-5}
\cmidrule(lr){6-7}
\cmidrule(lr){8-9}
\cmidrule(lr){10-11}
\cmidrule(lr){12-13}
\cmidrule(lr){14-15}
\cmidrule(lr){16-17}

Method
& Fine & Coarse
& Fine & Coarse
& Fine & Coarse
& Fine & Coarse
& Fine & Coarse
& Fine & Coarse
& Fine & Coarse
& Fine & Coarse \\
\midrule

MViTv2
& 45.3 & 48.4
& \textbf{47.2} & \textbf{63.3}
& 39.4 & 46.5
& 25.4 & 43.8
& 33.5 & 46.8
& 27.6 & 46.4
& 22.3 & 31.7
& 34.4 & 46.7 \\

VideoMAE
& \textbf{57.4} & \textbf{54.2}
& 41.2 & 54.7
& 33.6 & 37.7
& 27.7 & 46.0
& 34.2 & 40.8
& 30.5 & \textbf{51.3}
& 19.9 & 29.9
& 34.9 & 44.9 \\

InternVideo2
& 53.9 & 50.1
& 40.2 & 57.1
& \textbf{47.6} & \textbf{49.1}
& \textbf{37.0} & \textbf{53.5}
& \textbf{34.3} & \textbf{48.0}
& \textbf{33.4} & 46.7
& \textbf{23.0} & \textbf{36.6}
& \textbf{38.5} & \textbf{48.7} \\

SlowFast
& 39.5 & 44.1
& 38.6 & 53.3
& 26.5 & 31.9
& 23.7 & 43.6
& 24.7 & 33.9
& 21.7 & 42.0
& 18.2 & 29.6
& 27.6 & 39.8 \\

\midrule

V-JEPA (frozen)
& 51.2 & 47.1
& 31.7 & \textbf{56.9}
& 43.5 & \textbf{45.7}
& 29.0 & \textbf{45.9}
& \textbf{32.3} & \textbf{44.6}
& 28.2 & 40.9
& \textbf{20.0} & \textbf{32.1}
& 33.7 & 44.7 \\

PriVi (frozen)
& \textbf{57.0} & \textbf{51.4}
& \textbf{37.4} & 54.5
& \textbf{43.8} & 43.5
& \textbf{30.1} & 43.0
& 30.1 & 41.4
& \textbf{33.0} & \textbf{48.2}
& 17.9 & \textbf{32.1}
& \textbf{35.6} & \textbf{44.9} \\

\bottomrule
\end{tabular}
}
\end{table*}

We evaluate PrimateBench through four complementary benchmark tasks:
primate detection, multi-animal tracking, multi-label behavior classification, and spatiotemporal behavior detection.
Together, these tasks evaluate different aspects of primate video understanding, including spatial localization, temporal association, fine-grained behavior recognition, and joint localization and behavior prediction.

Beyond the main benchmarks, we further analyze behavior-wise recognition difficulty, cross-species generalization through single-source transfer and leave-one-species-out evaluation, and multi-species joint training.

\subsection{Experimental Setup}
\label{sec:experimental_setup}

\noindent\textbf{Data splits.}
For each species, we divide the annotated videos into training, validation, and test sets.
All samples originating from the same source video are assigned to the same split to prevent temporal leakage between training and evaluation.
We use the same splits across all compared methods.

\noindent\textbf{Primate detection.}
For the object detection benchmark, we formulate individual localization as a single-class detection task, treating all visible individuals as instances of a common primate category.
Detection frames and bounding boxes are derived from the same annotated videos used by the behavior benchmarks, while behavior labels are not used.
We preserve the same video-level training, validation, and test splits to avoid overlap between source videos across splits.

\noindent\textbf{Input clips.}
For behavior classification, each sample is constructed from a temporal window centered on the target individual.
Unless otherwise specified, we use a 2-second window and uniformly sample 16 frames from the window.
As all videos are standardized to 15 fps, this corresponds to sampling 16 frames from approximately 30 frames.

\subsection{Main Benchmark}
\label{sec:main_benchmark}

\subsubsection{Primate Detection}

We first evaluate whether individual primates can be reliably localized independently of their behavior.
This provides a basic measure of visual localization difficulty across species and separates localization errors from those arising in fine-grained behavior recognition.

\noindent\textbf{Baselines.}
We benchmark Faster R-CNN~\cite{fasterrcnn}, YOLO26s~\cite{jocher2026ultralyticsyolo26unifiedrealtime}, RT-DETR~\cite{lv2023detrs}, Deformable DETR~\cite{zhu2020deformable}, and YOLOX-S~\cite{yolox2021} as representative object detectors with different detection paradigms.
All models are fine-tuned as single-class primate detectors using the same species-specific training and test splits.

\noindent\textbf{Metrics.}
We report mAP@0.5 and recall@0.5 using IoU-based matching between predicted and ground-truth boxes.
We additionally report the mean IoU of matched detections to characterize localization quality.

\noindent\textbf{Results.}
Table~\ref{tab:primate_detection} reports detection performance across the seven species.
The relative performance of the detectors varies across both species and evaluation metrics.
Faster R-CNN and Deformable DETR achieve the same highest average AP (77.6\%) at the reported precision, while Deformable DETR achieves the highest average recall.
Faster R-CNN obtains the highest average IoU of matched detections.
These results indicate that no single detector consistently dominates across all species and metrics.

\subsubsection{Multi-Animal Tracking}

Beyond detecting individual primates in isolated frames, behavioral analysis often requires maintaining their trajectories over time.
We therefore evaluate multi-animal tracking under a common detection setting to examine how reliably existing trackers associate primates across frames.

\noindent\textbf{Baselines.}
We compare SORT~\cite{Bewley2016_sort}, ByteTrack~\cite{zhang2022bytetrack}, OC-SORT~\cite{cao2023observation}, and DeepSORT~\cite{Wojke2017simple}.
To make the comparison focus on temporal association rather than differences in detection quality, all trackers use the same Deformable DETR detections.

\noindent\textbf{Metrics.}
We report HOTA~\cite{Luiten2020HOTAAH}, Association Accuracy (AssA)~\cite{Luiten2020HOTAAH}, IDF1~\cite{10.1007/978-3-319-48881-3_2}, and MOTA~\cite{bernardin2008evaluating}, capturing complementary aspects of detection, association, identity preservation, and overall tracking accuracy.

\noindent\textbf{Results.}
Table~\ref{tab:tracking} reports tracking performance across all seven species.
ByteTrack obtains the highest average HOTA, AssA, and IDF1, while SORT achieves the highest average MOTA.
However, performance varies considerably across species.
For example, ByteTrack performs strongly on Rhesus, Capuchin, Gorilla, Mandrill, Lemur, and Chimpanzee in terms of HOTA, whereas DeepSORT achieves the highest HOTA on Slow Loris.
These differences indicate that association difficulty varies substantially across species and recording conditions even when the underlying detections are fixed.

\subsubsection{Multi-label Behavior Classification}

\begin{table*}[t]
\centering
\caption{
\textbf{Spatiotemporal behavior detection on the PrimateBench test set.}
We report fine-grained and coarse-grained mAP@0.5 (\%) for each species. 
}
\label{tab:behavior_detection}
\vspace{-10pt}
\resizebox{\textwidth}{!}{
\begin{tabular}{l*{8}{cc}}
\toprule
& \multicolumn{2}{c}{Rhesus}
& \multicolumn{2}{c}{Slow Loris}
& \multicolumn{2}{c}{Capuchin}
& \multicolumn{2}{c}{Gorilla}
& \multicolumn{2}{c}{Mandrill}
& \multicolumn{2}{c}{Lemur}
& \multicolumn{2}{c}{Chimpanzee}
& \multicolumn{2}{c}{Avg.} \\
\cmidrule(lr){2-3}
\cmidrule(lr){4-5}
\cmidrule(lr){6-7}
\cmidrule(lr){8-9}
\cmidrule(lr){10-11}
\cmidrule(lr){12-13}
\cmidrule(lr){14-15}
\cmidrule(lr){16-17}

Method
& Fine & Coarse
& Fine & Coarse
& Fine & Coarse
& Fine & Coarse
& Fine & Coarse
& Fine & Coarse
& Fine & Coarse
& Fine & Coarse \\
\midrule

AlphaChimp
& \textbf{38.7} & 35.2
& 26.4 & \textbf{34.6}
& 21.2 & \textbf{24.4}
& \textbf{19.0} & 30.8
& 19.4 & \textbf{27.3}
& 12.5 & 19.0
& 10.8 & \textbf{14.6}
& \textbf{21.1} & \textbf{26.6} \\

YOLO26s + SlowFast
& 37.0 & \textbf{38.3}
& \textbf{28.9} & 32.8
& 13.8 & 17.1
& 6.9 & 17.6
& 12.2 & 15.8
& 7.5 & 16.3
& 5.0 & 9.3
& 15.9 & 21.0 \\

YOLO26s + InternVideo2
& 34.9 & 32.4
& 16.4 & 14.9
& \textbf{24.5} & 18.7
& 17.8 & 25.6
& \textbf{22.6} & 26.3
& \textbf{15.5} & \textbf{20.4}
& 8.9 & 14.2
& 20.1 & 21.8 \\

EVAD & 18.2 & 18.2
     & 18.4 & 21.4
     & 16.3 & 16.7
     & 18.4 & \textbf{32.6}
     & 19.9 & \textbf{27.3}
     & 6.6  & 9.3
     & \textbf{11.1} & 14.2
     & 15.6 & 20.0 \\

\bottomrule
\end{tabular}
}
\end{table*}

\input{figures/failure_case}

We next evaluate fine-grained behavior recognition when the target individual is given.
This setting isolates behavior recognition from errors caused by individual localization and allows us to compare behavior recognition performance across species.
Because multiple primate behaviors can occur simultaneously, the task is formulated as multi-label classification.

\noindent\textbf{Baselines.}
We compare MViTv2~\cite{li2021improved}, VideoMAE~\cite{tong2022videomae}, InternVideo2~\cite{wang2024internvideo2}, and SlowFast~\cite{feichtenhofer2019slowfastnetworksvideorecognition}.
We additionally evaluate PriVi~\cite{mueller2026privi}, a primate-specific
video-pretrained model, alongside its V-JEPA~\cite{bardes2024revisitingfeaturepredictionlearning}
backbone using frozen encoders and identical
attentive classification heads.

\noindent\textbf{Metrics.}
We report fine-grained and coarse-grained mAP.

\noindent\textbf{Results.}
Table~\ref{tab:classification} summarizes classification performance across the seven species.
Performance varies substantially across species and models, reflecting differences in behavioral vocabulary, visual appearance, and class distribution.
InternVideo2 achieves the highest average performance at both the fine-grained and coarse-grained levels, with 38.5\% and 48.7\% mAP, respectively.
PriVi improves the average fine-grained mAP
over the original V-JEPA from 33.7\% to 35.6\%,
suggesting benefits from primate-specific
video pretraining, although their coarse-grained
performance remains comparable.
Nevertheless, the strongest model differs for individual species, indicating that no single video representation is uniformly optimal across all primate behavior domains.

\subsubsection{Spatiotemporal Behavior Detection}
Finally, we evaluate the more challenging setting in which the target individual is not provided.
Models process a 16-frame video clip to localize each visible individual at the evaluation frame and assign one or more behavior labels to each localized individual.

\noindent\textbf{Metrics.}
We report behavior mAP@0.5 under spatial IoU matching between predicted and ground-truth individuals at annotated frames.

\noindent\textbf{Baselines.}
We compare four approaches with different strategies for combining localization and behavior recognition.
AlphaChimp~\cite{ma2026alphachimp} jointly predicts individual locations and behavior labels, while EVAD~\cite{chen2023efficient} provides an alternative end-to-end spatiotemporal action detection architecture.
We additionally evaluate two-stage YOLO26s + SlowFast / InternVideo2 pipelines that first perform primate detection and then predict behaviors conditioned on the detected boxes.

\noindent\textbf{Results.}
Table~\ref{tab:behavior_detection} reports fine-grained and coarse-grained mAP@0.5 across the seven species.
AlphaChimp achieves the highest average performance
at both the fine-grained and coarse-grained levels, with
21.1\% and 26.6\% mAP, respectively.
YOLO26s + InternVideo2 achieves the second-highest
average fine-grained mAP (20.1\%), narrowing the
gap with AlphaChimp.
However, the relative ranking varies substantially across species.
For example, YOLO26s + SlowFast achieves the strongest fine-grained performance on Slow Loris, whereas EVAD achieves the strongest coarse-grained performance on Gorilla and the strongest fine-grained performance on Chimpanzee.
These results indicate that joint and two-stage approaches exhibit complementary strengths depending on the species and behavior granularity.

\noindent\textbf{Qualitative Results.}
Figure~\ref{fig:failure} illustrates representative failure cases of AlphaChimp. Even when multiple individuals are localized, the model may assign incorrect behavior labels, particularly in scenes involving close interactions. Localization errors also arise under substantial occlusion, highlighting the challenges of jointly detecting individuals and recognizing their behaviors.

%% file: figures/failure_case.tex
\begin{figure}
\centering
\includegraphics[width=\linewidth]{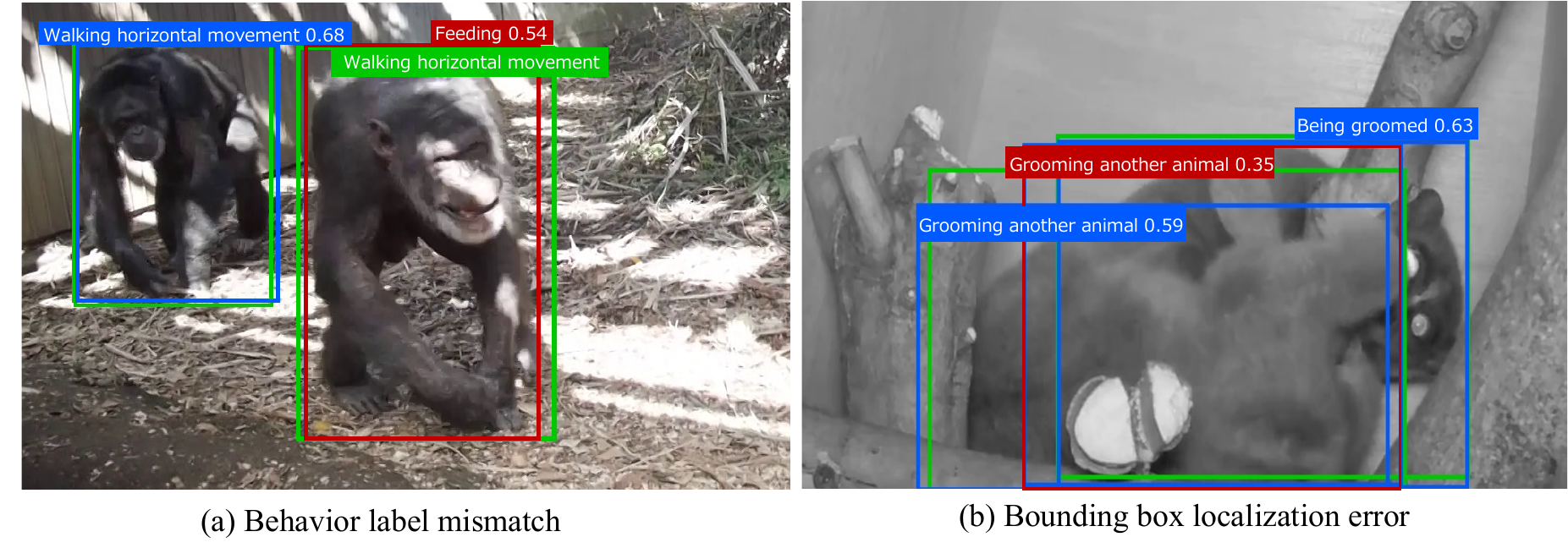}
\caption{
 \textbf{Failure cases of AlphaChimp.}
}
\label{fig:failure}
\vspace{-10pt}
\end{figure}

%% file: sec/6_discussion.tex
\section{Further Analysis}
\label{sec:discussion}

\subsection{Behavior-wise Recognition Analysis}
\label{sec:behavior_analysis}
\input{figures/number_cor}
\input{figures/per_group_ap}
\input{figures/general}

\begin{table}[t]
\centering
\begin{minipage}[t]{0.49\columnwidth}
\centering
\caption{
\textbf{LOSO generalization.}
Fine-grained mAP (\%) on 13 shared behaviors.
}
\label{tab:loso}
\vspace{2pt}
\resizebox{\linewidth}{!}{
\begin{tabular}{lrrr}
\toprule
Species & Single & LOSO & $\Delta$ \\
\midrule
Rhesus
& 58.0 & \textbf{60.6} & \gain{+2.6} \\
Slow Loris
& \textbf{48.0} & 38.5 & \loss{-9.5} \\
Capuchin
& 43.8 & \textbf{46.8} & \gain{+3.0} \\
Gorilla
& \textbf{35.8} & 32.5 & \loss{-3.3} \\
Mandrill
& \textbf{46.2} & 38.3 & \loss{-7.9} \\
Lemur
& 36.0 & \textbf{37.8} & \gain{+1.8} \\
Chimpanzee
& 24.8 & \textbf{33.9} & \gain{+9.1} \\
\midrule
Avg.
& \textbf{41.8} & 41.2 & \loss{-0.6} \\
\bottomrule
\end{tabular}
}
\end{minipage}%
\hfill
\begin{minipage}[t]{0.49\columnwidth}
\centering
\caption{
\textbf{Multi-species joint training.}
Fine-grained mAP (\%) on all behavior classes.
}
\label{tab:pooled}
\vspace{2pt}
\resizebox{\linewidth}{!}{
\begin{tabular}{lrrr}
\toprule
Species & Single & Pooled & $\Delta$ \\
\midrule
Rhesus
& 53.9 & \textbf{62.1} & \gain{+8.2} \\
Slow Loris
& 40.2 & \textbf{50.8} & \gain{+10.6} \\
Capuchin
& 47.6 & \textbf{48.3} & \gain{+0.7} \\
Gorilla
& \textbf{37.0} & 36.7 & \loss{-0.3} \\
Mandrill
& 34.3 & \textbf{40.2} & \gain{+5.9} \\
Lemur
& 33.4 & \textbf{37.5} & \gain{+4.1} \\
Chimpanzee
& 23.0 & \textbf{33.1} & \gain{+10.1} \\
\midrule
Avg.
& 38.5 & \textbf{44.1} & \gain{+5.6} \\
\bottomrule
\end{tabular}
}
\end{minipage}
\end{table}

We further analyze the behavior classification results of InternVideo2 to characterize variation in recognition performance across behaviors.
Figure~\ref{fig:frequency_ap} compares training segment frequency with test AP for InternVideo2 across representative species.
While performance is strongly associated with training frequency for Rhesus macaques, the relationship is substantially weaker for Gorilla, indicating that class frequency alone does not explain behavior recognition performance.

We additionally examine whether recognition performance differs systematically across broader behavioral categories.
As shown in Fig.~\ref{fig:category_ap}, locomotion and inactive behaviors are recognized relatively well across species, whereas maintenance, exploring, and agonistic categories show lower average performance.
The large variation across species within several categories further shows that recognition difficulty depends on both behavior type and species.

\subsection{Cross-Species Behavior Generalization}

We investigate whether behavior representations
learned from one or multiple primate species
generalize to unseen species.

\noindent\textbf{Setup.}
We evaluate cross-species generalization under
two settings.
First, we directly evaluate species-specific
InternVideo2 models on the test sets of all seven
species without additional training.
Second, we conduct leave-one-species-out (LOSO)
evaluation, training InternVideo2 on six species
and testing on the held-out seventh species.
Both settings use 13 behaviors shared across
all seven species.

\noindent\textbf{Evaluation.}
For single-source transfer, predictions are aligned
to the shared label space and evaluated using mAP,
yielding a $7\times7$ transfer matrix.
For LOSO, we compare the held-out mAP against
single-species models evaluated on the same
13 shared behaviors.

\noindent\textbf{Results.}
Figure~\ref{fig:transfer} shows that transferability
differs substantially across behavior types.
For visualization, we present five of the seven
broader behavioral domains: Feeding, Inactive,
Locomotion, Maintenance, and Social.
Locomotion and inactive behaviors transfer relatively
consistently, whereas maintenance and social behaviors
are more species-dependent.
Cross-species transfer is also asymmetric;
for example, Rhesus macaques achieve high mAP
as a target species for several groups but
transfer poorly to other species as a source.

The LOSO results in Table~\ref{tab:loso} change this picture. Without any training data from the target species, LOSO reaches 41.2\% average mAP, comparable to the 41.8\% of single-species models, and outperforms them on four of seven species (up to +9.1 pp on Chimpanzee, whose single-species model is the weakest). Performance drops on Slow Loris (-9.5 pp) and Mandrill (-7.9 pp), indicating that some species remain poorly covered by the other six. Combining source species thus yields more reliable transfer than any single source.

\subsection{Multi-Species Joint Training}

We investigate whether jointly training on multiple
primate species benefits behavior recognition.
Table~\ref{tab:pooled} compares species-specific
models with a single model trained on all seven species.
Joint training improves performance on six of the seven
species, increasing average mAP from 38.5\% to 44.1\%.
The largest gains are observed for Slow Loris (+10.6),
Chimpanzee (+10.1), and Rhesus (+8.2).
These results suggest that learning from multiple species
can improve species-level behavior recognition, highlighting
the benefits of multi-species training beyond direct
cross-species transfer.

%% file: figures/number_cor.tex
\begin{figure}
\centering
\includegraphics[width=\linewidth]{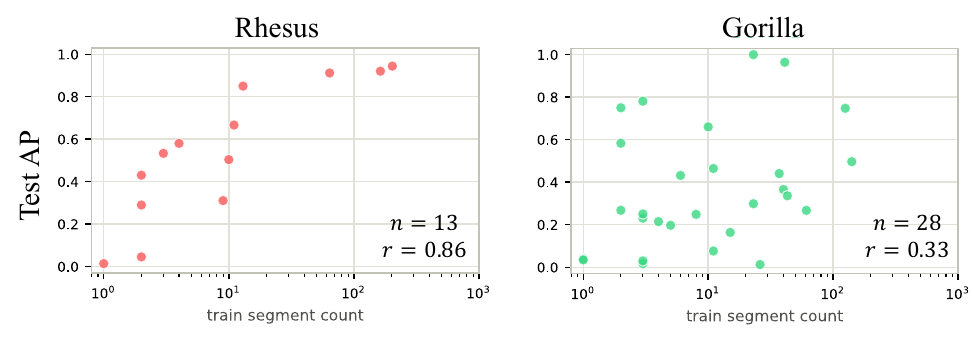}
\vspace{-10pt}
\caption{
    \textbf{Relationship between behavior frequency in the training set and test AP for representative species.}
    Pearson correlation coefficients are computed between log training frequency and AP. n denotes the number of evaluated behavior classes.
    }
\label{fig:frequency_ap}
\end{figure}

%% file: figures/per_group_ap.tex
\begin{figure}
\centering
\includegraphics[width=\linewidth]{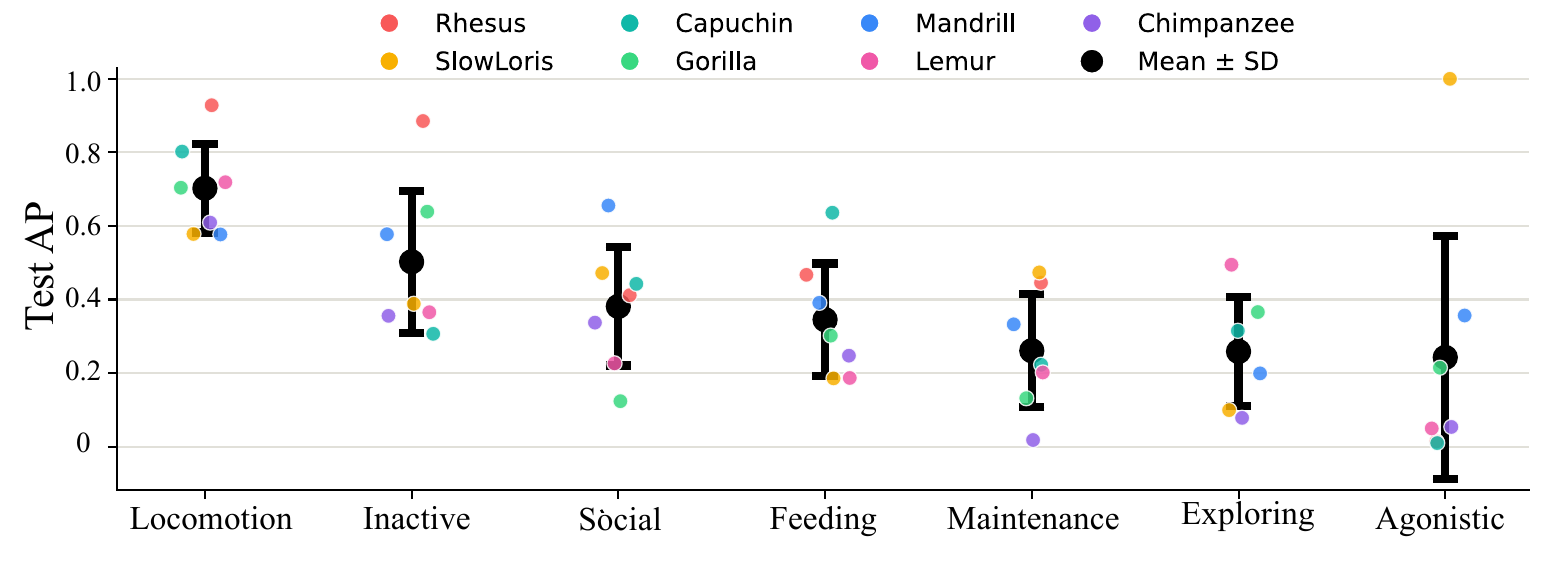}
    \caption{
     \textbf{Category-wise behavior recognition performance across species using InternVideo2.}
    Each colored point represents one species, and black markers show the mean and standard deviation across species.
    }
    \vspace{-15pt}
\label{fig:category_ap}

\end{figure}

%% file: figures/general.tex
\begin{figure*}
\centering
\includegraphics[width=\linewidth]{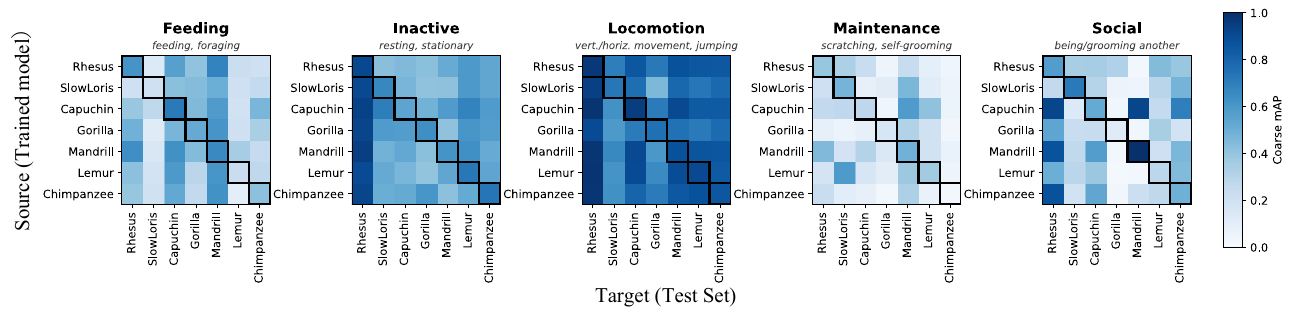}
\vspace{-15pt}
\caption{
 \textbf{Cross-species transfer across five shared behavioral domains.}
Each matrix reports mAP over the shared fine-grained behaviors belonging to the corresponding domain, with source species on the vertical axis and target species on the horizontal axis. }
\vspace{-10pt}
\label{fig:transfer}
\end{figure*}

%% file: sec/7_conclusion.tex
\section{Conclusion}

We introduced PrimateBench, a benchmark for multi-species primate behavior understanding.
Our dataset covers seven primate species across multiple recording sites and provides individual-level bounding boxes, tracking annotations, and fine-grained behavior annotations under the supervision of primate researchers.
Our experiments show that substantial room for improvement remains even with recent video models. Transfer from a single species is unreliable, whereas training across species generalizes to unseen species and improves recognition overall.

We hope PrimateBench will advance computer vision research on primate behavior and support automated recognition systems for primate research and animal welfare.

\section{Acknowledgment}
This work was supported in part by JST ACT-X (JPMJAX26LD), JST ASPIRE (JPMJAP2303), the Murata Science and Education Foundation (26BR-026), JSPS KAKENHI (24K00167), and the Great Ape Information Network (GAIN; https://shigen.nig.ac.jp/gain/).

We thank Tomoko Matsusaka, Kosuke Takeda, Sae Iwami, Alex Barrington, and Yu Nakayama for their contributions to data collection and annotation.

We gratefully acknowledge the Japan Monkey Centre, Kyoto City Zoo, Chiba City Zoological Park, Colchester Zoo, and Kumamoto Sanctuary, Kyoto University, for providing video data, and the Wildlife Research Center, Kyoto University, for its research support.

%% file: sec/X_suppl.tex
\renewcommand{\thesection}{\Alph{section}}
\renewcommand{\thetable}{\Alph{table}}
\renewcommand{\thefigure}{\Alph{figure}}
\setcounter{section}{0}
\setcounter{figure}{0}
\setcounter{table}{0}

\clearpage
\setcounter{page}{1}
\maketitlesupplementary


\section{Dataset Details}
\label{sec:supp_dataset}

PrimateBench comprises 542 annotated video clips
covering seven primate species, with a total duration
of 610.5 minutes.
The dataset contains 1,162,080 bounding-box annotations
and 7,803 behavior segments across 39 fine-grained
behavior categories.

The recordings span 32 species-specific recording sites
across four zoos and two sanctuaries, capturing diverse
environments and camera viewpoints.
All videos are standardized to 15 frames per second.
The dataset provides individual-level bounding boxes,
tracking identities, and temporally dense multi-label
behavior annotations.

\subsection{Species-Specific Ethograms}
\label{sec:supp_ethograms}

PrimateBench employs species-specific ethograms to capture
the behavioral diversity of seven primate species while
maintaining consistent definitions for shared behaviors.
The dataset comprises 39 fine-grained behavior categories,
of which 13 are shared across all seven species.
In addition to common behaviors such as locomotion,
feeding, and grooming, the ethograms include behaviors annotated only for particular species in PrimateBench, such as anointing in capuchins and sunbathing in ring-tailed lemurs.
Table~\ref{tab:supp_ethogram} presents the complete behavior vocabulary and its correspondence across species,
together with the associated coarse-grained categories.

\noindent\textbf{Ethical Considerations.}
All data were collected and used following the necessary
approval procedures and with appropriate permissions
from the participating institutions.
Any individuals incidentally captured in the recordings
are anonymized to protect their privacy.

\begin{table*}[t]
\centering
\caption{\textbf{Species-specific behavioral taxonomy in PrimateBench.}
The 39 fine-grained behaviors are organized by coarse-grained
category. Checkmarks indicate behaviors included in each
species' ethogram.
Ch: Chimpanzee; Go: Gorilla; Ma: Mandrill;
Rh: Rhesus macaque; Le: Ring-tailed lemur;
Ca: Capuchin monkey; SL: Slow loris.}
\label{tab:supp_ethogram}
\scriptsize
\setlength{\tabcolsep}{5pt}
\renewcommand{\arraystretch}{1.05}
\begin{tabular}{llccccccc}
\toprule
Fine-grained behavior & Coarse category
& Ch & Go & Ma & Rh & Le & Ca & SL \\
\midrule
aggressive & Agonistic
& \checkmark & \checkmark & \checkmark & -- & \checkmark & \checkmark & \checkmark \\
anointing & Maintenance
& -- & -- & -- & -- & -- & \checkmark & -- \\
attentive\_to\_outside & Exploring
& \checkmark & \checkmark & \checkmark & \checkmark & \checkmark & \checkmark & -- \\
avoidance & Agonistic
& \checkmark & \checkmark & \checkmark & \checkmark & \checkmark & \checkmark & \checkmark \\
bed\_building & Solitary
& \checkmark & \checkmark & -- & -- & -- & -- & -- \\
being\_carried & Social
& -- & \checkmark & -- & -- & \checkmark & -- & -- \\
being\_groomed & Social
& \checkmark & \checkmark & \checkmark & \checkmark & \checkmark & \checkmark & \checkmark \\
carry & Social
& -- & \checkmark & -- & -- & \checkmark & -- & -- \\
display & Agonistic
& \checkmark & \checkmark & -- & -- & -- & -- & -- \\
exploring & Exploring
& \checkmark & \checkmark & \checkmark & \checkmark & \checkmark & \checkmark & \checkmark \\
feeding & Feeding
& \checkmark & \checkmark & \checkmark & \checkmark & \checkmark & \checkmark & \checkmark \\
foraging & Feeding
& \checkmark & \checkmark & \checkmark & \checkmark & \checkmark & \checkmark & \checkmark \\
genital\_inspection & Social
& -- & \checkmark & \checkmark & -- & -- & -- & -- \\
genital\_presenting & Social
& -- & \checkmark & \checkmark & -- & -- & -- & -- \\
grooming\_another\_animal & Social
& \checkmark & \checkmark & \checkmark & \checkmark & \checkmark & \checkmark & \checkmark \\
hair\_plucking\_eating & Abnormal repetitive
& -- & -- & \checkmark & -- & -- & -- & -- \\
hand\_sucking & Abnormal repetitive
& -- & -- & -- & -- & \checkmark & -- & -- \\
head\_throw\_back & Abnormal repetitive
& -- & -- & -- & -- & \checkmark & \checkmark & -- \\
jumping & Locomotion
& \checkmark & \checkmark & \checkmark & \checkmark & \checkmark & \checkmark & \checkmark \\
licking\_surface & Abnormal repetitive
& -- & -- & \checkmark & -- & \checkmark & \checkmark & -- \\
locomotory\_pacing & Abnormal repetitive
& -- & -- & \checkmark & -- & \checkmark & -- & -- \\
manipulate\_enrichment\_feeding & Feeding
& \checkmark & \checkmark & \checkmark & -- & \checkmark & -- & \checkmark \\
object\_manipulation & Exploring
& \checkmark & \checkmark & \checkmark & -- & -- & \checkmark & -- \\
other\_locomotion & Locomotion
& \checkmark & \checkmark & -- & -- & \checkmark & -- & \checkmark \\
other\_social & Social
& \checkmark & \checkmark & \checkmark & -- & \checkmark & \checkmark & \checkmark \\
peering & Social
& -- & \checkmark & -- & -- & -- & -- & -- \\
provoking & Social
& -- & \checkmark & -- & -- & -- & -- & -- \\
resting & Inactive
& \checkmark & \checkmark & \checkmark & \checkmark & \checkmark & \checkmark & \checkmark \\
scent\_marking\_behaviors & Social
& -- & -- & -- & -- & \checkmark & -- & \checkmark \\
scratching & Maintenance
& \checkmark & \checkmark & \checkmark & \checkmark & \checkmark & \checkmark & \checkmark \\
self\_grooming & Maintenance
& \checkmark & \checkmark & \checkmark & \checkmark & \checkmark & \checkmark & \checkmark \\
self\_injurious & Abnormal repetitive
& -- & -- & \checkmark & -- & \checkmark & -- & -- \\
silent\_bare\_teeth\_face & Social
& -- & -- & -- & -- & -- & \checkmark & -- \\
social\_play & Social
& \checkmark & \checkmark & -- & -- & \checkmark & -- & \checkmark \\
solitary\_play & Solitary
& -- & \checkmark & -- & -- & -- & -- & -- \\
stationary & Inactive
& \checkmark & \checkmark & \checkmark & \checkmark & \checkmark & \checkmark & \checkmark \\
sunbathing & Maintenance
& -- & -- & -- & -- & \checkmark & -- & -- \\
vertical\_movement & Locomotion
& \checkmark & \checkmark & \checkmark & \checkmark & \checkmark & \checkmark & \checkmark \\
walking\_horizontal\_movement & Locomotion
& \checkmark & \checkmark & \checkmark & \checkmark & \checkmark & \checkmark & \checkmark \\
\bottomrule
\end{tabular}
\end{table*}

\subsection{Behavior Definitions}

Table~\ref{tab:behavior_definitions} provides operational definitions
for all 39 fine-grained behaviors in PrimateBench. The behavior names
and coarse-grained categories follow the taxonomy in Table~A.

\begin{table*}[p]
\centering
\caption{\textbf{Definitions of the 39 fine-grained behaviors in PrimateBench.}
Behavior labels and coarse-grained categories follow Table~A.}
\label{tab:behavior_definitions}
\fontsize{7.1}{8.0}\selectfont
\setlength{\tabcolsep}{4pt}
\renewcommand{\arraystretch}{1.05}
\begin{tabular}{p{0.235\textwidth}p{0.135\textwidth}p{0.575\textwidth}}
\toprule
Behavior & Category & Definition \\
\midrule
aggressive & Agonistic & Aggressive interaction directed at another individual, such as biting, charging, cuffing, chasing, or slapping. \\
anointing & Maintenance & Rubbing plant material or other substances onto one's own body or fur. \\
attentive to outside & Exploring & Directing attention outside the enclosure, without interacting socially with visitors or staff. \\
avoidance & Agonistic & Moving away from another individual to avoid or end an interaction. \\
bed building & Solitary & Constructing or modifying a resting site by manipulating its materials. \\
being carried & Social & Being supported off the ground by another individual while that individual moves. \\
being groomed & Social & Having one's fur or skin examined or manipulated by another individual using fingers, lips, or teeth. \\
carry & Social & Moving while carrying another individual entirely off the ground. \\
display & Agonistic & Performing conspicuous aggressive or attention-getting displays, such as chest-beating, stomping, swaying, or charging movements. \\
exploring & Exploring & Investigating the surroundings by sniffing, visually scanning, or touching, independently of food searching. \\
feeding & Feeding & Eating food while stationary, either sitting or standing. \\
foraging & Feeding & Searching for, locating, extracting, collecting, or manipulating potential food in the environment. \\
genital inspection & Social & Visually or olfactorily inspecting another individual's anogenital region. \\
genital presenting & Social & Turning the hips or anogenital region toward another individual, often while looking back. \\
grooming another animal & Social & Examining or manipulating another individual's fur or skin using fingers, lips, or teeth. \\
hair plucking eating & Abnormal repetitive & Pulling hair from one's own body or putting plucked hair in the mouth, including chewing or swallowing it. \\
hand sucking & Abnormal repetitive & Placing the hand or fingers in the mouth and sucking them. \\
head throw back & Abnormal repetitive & Tossing the head backward or in a circular motion. \\
jumping & Locomotion & Jumping from one location to another. \\
licking surface & Abnormal repetitive & Licking a surface or structure in the enclosure. \\
locomotory pacing & Abnormal repetitive & Repeating the same locomotor route or movement pattern for at least three cycles. \\
manipulate enrichment feeding & Feeding & Manipulating an enrichment device to obtain food, including tool use when applicable. \\
object manipulation & Exploring & Manipulating an object that is not food, independently of feeding. \\
other locomotion & Locomotion & Locomotor behavior not covered by the specified locomotion labels, excluding stereotypic movement. \\
other social & Social & Social behavior not covered by the other defined social labels. \\
peering & Social & Bringing the face close to another individual and inspecting them attentively. \\
provoking & Social & Approaching another individual, initiating brief contact or attention-seeking behavior, and rapidly moving away. \\
resting & Inactive & Remaining inactive and unalert, often with the head lowered or eyes closed. \\
scent marking behaviors & Social & Depositing scent on objects or surfaces through species-typical marking actions, such as rubbing scent-bearing body parts or urine marking. \\
scratching & Maintenance & Repeatedly moving digits over one's fur or skin in a scratching motion. \\
self grooming & Maintenance & Examining or manipulating one's own fur or skin using fingers, lips, or teeth. \\
self injurious & Abnormal repetitive & Injuring one's own body using teeth, claws, or nails. \\
silent bare teeth face & Social & Retracting the lips to expose the teeth in a silent facial display. \\
social play & Social & Engaging in reciprocal playful interactions, such as chasing, wrestling, or mock-biting. \\
solitary play & Solitary & Performing vigorous or exaggerated playful movements without another participating individual. \\
stationary & Inactive & Remaining in the same location without another apparent activity while attentive to the surroundings. \\
sunbathing & Maintenance & Sitting upright in sunlight with the ventral surface toward the sun and arms open. \\
vertical movement & Locomotion & Moving vertically through the environment, including climbing or descending. \\
walking horizontal movement & Locomotion & Moving along a horizontal surface using the limbs, excluding stereotypic locomotion. \\
\bottomrule
\end{tabular}
\end{table*}

Although the complete taxonomy contains nine coarse-grained
behavioral categories, the 13 behaviors shared across all
seven species span only seven categories, excluding
Abnormal Repetitive and Solitary.

To provide a consistent annotation framework across
species, we define each fine-grained behavior using
a species-specific ethogram developed with primate
researchers. Shared behaviors follow common definitions
across species, while species-specific behaviors capture
distinct behavioral characteristics and repertoires.

\subsection{Annotation Quality Control}

Behavioral annotations were primarily conducted by
the research team. For some species (Mandrill, Capuchin,
and Slow Loris), external annotators assisted with
initial labeling of relatively straightforward videos
containing repetitive or easily identifiable behaviors.

All externally annotated behavioral data underwent
detailed manual review by the research team, including
verification of behavior labels, temporal boundaries,
and co-occurring behaviors.
Among annotations produced by the research team,
approximately 3\% of videos required revisions,
while approximately 83\% of videos flagged as uncertain
during annotation were revised following further review.

For externally annotated data, approximately 74\%
of videos underwent revisions.
At the segment level, 43.0\% of the initial segments
were removed or refined, and 45.8\% of the final
segments were newly introduced or refined during review.
These figures include even minor adjustments to
temporal boundaries.

Segments left unchanged were typically long, sustained
behaviors such as continuous feeding or resting,
whereas revisions focused on capturing brief behaviors,
identifying co-occurring behaviors, and refining
temporal boundaries.
This detailed review process was designed to ensure
that subtle behavioral events were adequately captured
in addition to readily identifiable behaviors.
All annotations in PrimateBench are the final
post-review versions.

\subsection{Dataset Split Statistics}

Table~\ref{tab:split_statistics} summarizes the
number of video frames, bounding boxes, and
frame-wise behavior labels across the training,
validation, and test splits for each species.
Multiple behavior labels assigned to the same
individual in a frame are counted separately.

\begin{table*}[t]
\centering
\caption{\textbf{Dataset split statistics.}
Number of video frames, bounding boxes, and
individual-level frame-wise behavior labels
for each species and split.
K denotes thousands.}
\label{tab:split_statistics}
\small
\setlength{\tabcolsep}{5pt}
\renewcommand{\arraystretch}{1.15}
\begin{tabular}{lrrrrrrrrr}
\toprule
& \multicolumn{3}{c}{Train}
& \multicolumn{3}{c}{Val}
& \multicolumn{3}{c}{Test} \\
\cmidrule(lr){2-4}
\cmidrule(lr){5-7}
\cmidrule(lr){8-10}
Species
& Frames (K) & Boxes (K) & Labels (K)
& Frames (K) & Boxes (K) & Labels (K)
& Frames (K) & Boxes (K) & Labels (K) \\
\midrule
Rhesus
& 25.0 & 84.9 & 79.2
& 1.8  & 2.7  & 2.2
& 11.8 & 28.7 & 25.6 \\
Slow Loris
& 68.9 & 99.6 & 100.3
& 3.6  & 6.9  & 6.7
& 15.3 & 18.1 & 17.8 \\
Capuchin
& 53.7 & 152.3 & 146.8
& 0.6  & 1.3   & 1.2
& 15.5 & 44.2  & 43.9 \\
Gorilla
& 74.0 & 118.2 & 130.8
& 3.8  & 3.2   & 3.4
& 23.8 & 27.6  & 30.3 \\
Mandrill
& 70.8 & 162.8 & 163.0
& 3.1  & 3.8   & 4.0
& 22.0 & 43.2  & 44.6 \\
Lemur
& 82.4 & 150.4 & 149.2
& 12.7 & 68.5  & 50.5
& 18.3 & 32.9  & 33.2 \\
Chimpanzee
& 28.2 & 71.1 & 68.9
& 1.1  & 5.2  & 5.4
& 12.9 & 36.4 & 35.0 \\
\midrule
Total
& 403.0 & 839.3 & 838.1
& 26.7  & 91.5  & 73.4
& 119.6 & 231.1 & 230.4 \\
\bottomrule
\end{tabular}
\end{table*}

\section{Implementation Details}

\subsection{Primate Detection}

We evaluate five object detectors: Faster R-CNN,
YOLO26s, RT-DETR, Deformable DETR, and YOLOX-S.
All models are initialized from pretrained weights
and fine-tuned separately for each primate species.
Faster R-CNN uses a ResNet-50-FPN backbone with
COCO-pretrained weights, SGD with a learning rate
of 0.005, and a batch size of 4. It is trained for 20 epochs across all seven species.
YOLO26s and RT-DETR are initialized from
\texttt{yolo26s.pt} and \texttt{rtdetr-l.pt},
respectively, and trained for 50 epochs with
a batch size of 8. Deformable DETR uses the
SenseTime pretrained checkpoint, AdamW with
learning rates of $10^{-5}$ for the backbone
and $10^{-4}$ for other parameters, and a
batch size of 4 for 50 epochs.
YOLOX-S is initialized from COCO-pretrained
weights and trained for 50 epochs using SGD
with a learning rate of 0.00125 and a batch
size of 8.

Input resolutions follow the corresponding
model configurations: 1280 pixels for RT-DETR
and YOLOX-S, and a shortest side of 800 pixels
with a maximum longest side of 1333 pixels
for Deformable DETR. YOLO26s uses an input resolution of
$1280\times1280$ for all seven species.
All detectors are evaluated using a common
single-class AP protocol at an IoU threshold
of 0.5.

\subsection{Multi-Animal Tracking}

We evaluate SORT, ByteTrack, OC-SORT, and DeepSORT
using the same fixed detections from species-specific
Deformable DETR models. Detections are generated
densely for every frame of each test video, and
all trackers operate without additional training.
Tracker states and identities are initialized
independently for each video.

SORT uses a maximum track age of 30 frames,
a minimum of one hit, and an IoU matching threshold
of 0.3. ByteTrack uses a tracking confidence
threshold of 0.5, a track buffer of 30 frames,
and a matching threshold of 0.8.
OC-SORT uses a detection threshold of 0.5,
a maximum track age of 30 frames, and an IoU
threshold of 0.3. DeepSORT uses an ImageNet-pretrained
ResNet-18 encoder to extract appearance features
without primate-specific Re-ID training.
Its cosine matching threshold is 0.3, with a
maximum track age of 30 frames.

All methods use a detection confidence threshold
of 0.5 for track initialization or filtering,
while ByteTrack additionally retains low-confidence
detections for its second-stage association.
We evaluate tracking performance using the official TrackEval implementation, reporting HOTA, AssA, IDF1, and MOTA.

\subsection{Multi-label Behavior Classification}

We evaluate MViTv2-S, VideoMAE-Base,
InternVideo2-1B, SlowFast, V-JEPA, and PriVi.
MViTv2, VideoMAE, and InternVideo2 are
initialized from pretrained video models
and fine-tuned for multi-label behavior
classification. 

For MViTv2, VideoMAE, InternVideo2,
V-JEPA, and PriVi, we sample 16 frames
from a 2-second temporal window and resize
the input to $224\times224$ pixels.
Ground-truth bounding boxes are used
to extract target-individual crops, with
per-frame padding to preserve spatial context.
The shared training pipeline uses an effective
batch size of 8; gradient accumulation is
used for InternVideo2 to reduce GPU memory
requirements. Multi-label predictions are
trained using binary cross-entropy loss. We evaluate
the epoch-30 checkpoints for MViTv2,
VideoMAE, and InternVideo2.

For SlowFast, we use a ResNet-101 backbone
initialized with AVA-pretrained weights.
The Fast and Slow pathways process 32 and 8
frames, respectively, with a temporal sampling
stride of 2 and an input resolution of
$224 \times 224$.
We train the model for 50 epochs using AdamW,
with learning rates of $5\times10^{-5}$ for the
backbone and $5\times10^{-4}$ for the classification
head, a weight decay of 0.05, and an effective
batch size of 8.

V-JEPA and PriVi use identical ViT-L/16
architectures with frozen backbones and
trainable attentive classification heads.
Both models are trained for 30 epochs
using AdamW, with a batch size of 8,
a learning rate of $5\times10^{-4}$ for
the classification head, and a weight decay
of 0.05. A five-epoch linear warmup is
followed by cosine learning rate decay.
The only difference between the two models
is the pretrained backbone:
V-JEPA uses the original V-JEPA checkpoint,
whereas PriVi uses a backbone additionally
pretrained on primate videos.

Fine-grained mAP is computed by averaging
per-class average precision over classes
with positive test examples. For coarse-grained
evaluation, fine-grained ground-truth labels
are aggregated using logical OR, while
prediction scores are aggregated using
the maximum score within each category.

For multi-species joint training, we use the union
of species-specific ethograms, with classes outside
each species' ethogram encoded as negative labels.

\subsection{Spatiotemporal Behavior Detection}

We evaluate AlphaChimp, EVAD, and two-stage
pipelines combining YOLO26s with SlowFast
or InternVideo2. AlphaChimp uses a
Swin-L-based backbone with an end-to-end
detection and behavior recognition head,
processing 8 frames at a resolution of
576 pixels. EVAD uses a ViT-L backbone
with 32-frame inputs at $288\times288$
resolution. Both models are trained for
50 epochs. Ground-truth boxes are used
for matching and supervision during training,
while individual locations and behavior
labels are predicted jointly at inference.

The two-stage pipelines first detect
individuals using YOLO26s and then
classify their behaviors using the
corresponding video backbone.
SlowFast processes 32 frames through its Fast pathway
and 8 temporally subsampled frames through its
Slow pathway, producing a single joint prediction.
YOLO26s + InternVideo2 uses 16 frames.
Both pipelines use $224\times224$ input resolution.
The SlowFast and InternVideo2 classifiers
are trained for 50 and 30 epochs,
respectively. Both pipelines use predicted
boxes rather than ground-truth boxes
during evaluation.

For all methods, evaluation frames are
sampled from annotated behavior segments.
Segments shorter than 10 seconds contribute
one evaluation point at the temporal center,
while longer segments contribute three points
at 25\%, 50\%, and 75\% of their duration.
Spatiotemporal detection performance is
measured using behavior mAP at a spatial
IoU threshold of 0.5.

Each method uses its native temporal configuration;
the 16-frame setting described in the main paper
corresponds to the InternVideo2-based pipeline.

\section{Additional Experiments}

\subsection{Qualitative Primate Detection Results}
\label{sec:supp_detection_viz}

\begin{figure*}[p]
    \centering
    \includegraphics[
        width=\textwidth,
        height=0.88\textheight,
        keepaspectratio
    ]{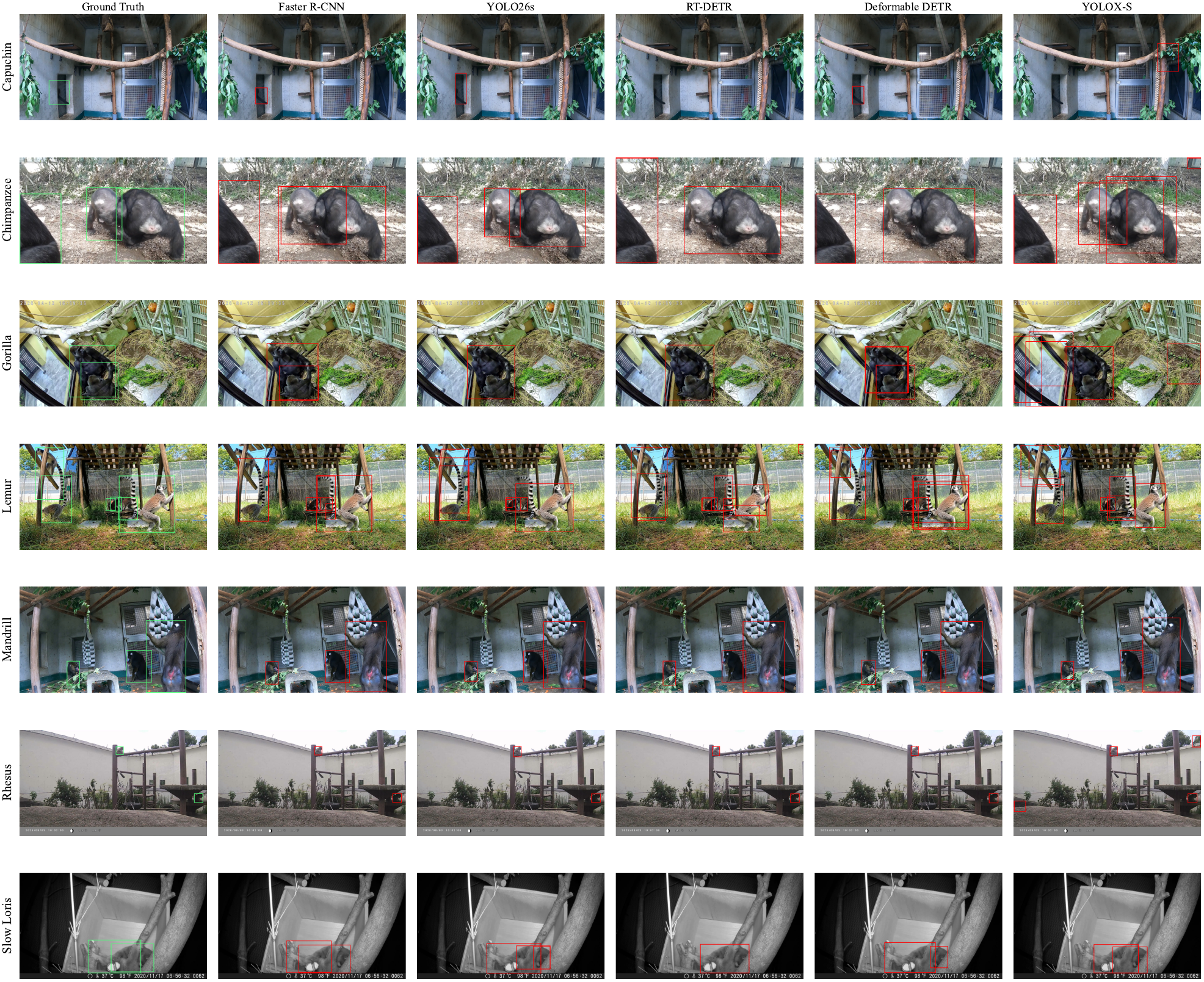}
    \caption{\textbf{Qualitative primate detection results
    across seven species.}
    Each row corresponds to a primate species, and
    each column shows ground-truth annotations or
    predictions from one of five object detectors.
    Red bounding boxes indicate annotated or
    predicted primate locations.}
    \label{fig:det_all}
\end{figure*}

Figure~\ref{fig:det_all} presents qualitative detection
results across all seven primate species.
For each species, we compare the predictions of five
object detectors on the same test frame, allowing
direct visual comparison of localization performance.

\subsection{Qualitative Spatiotemporal Behavior Detection Results}
\label{sec:supp_action_viz}

\begin{figure*}[p]
    \centering
    \includegraphics[
        width=\textwidth,
        height=0.88\textheight,
        keepaspectratio
    ]{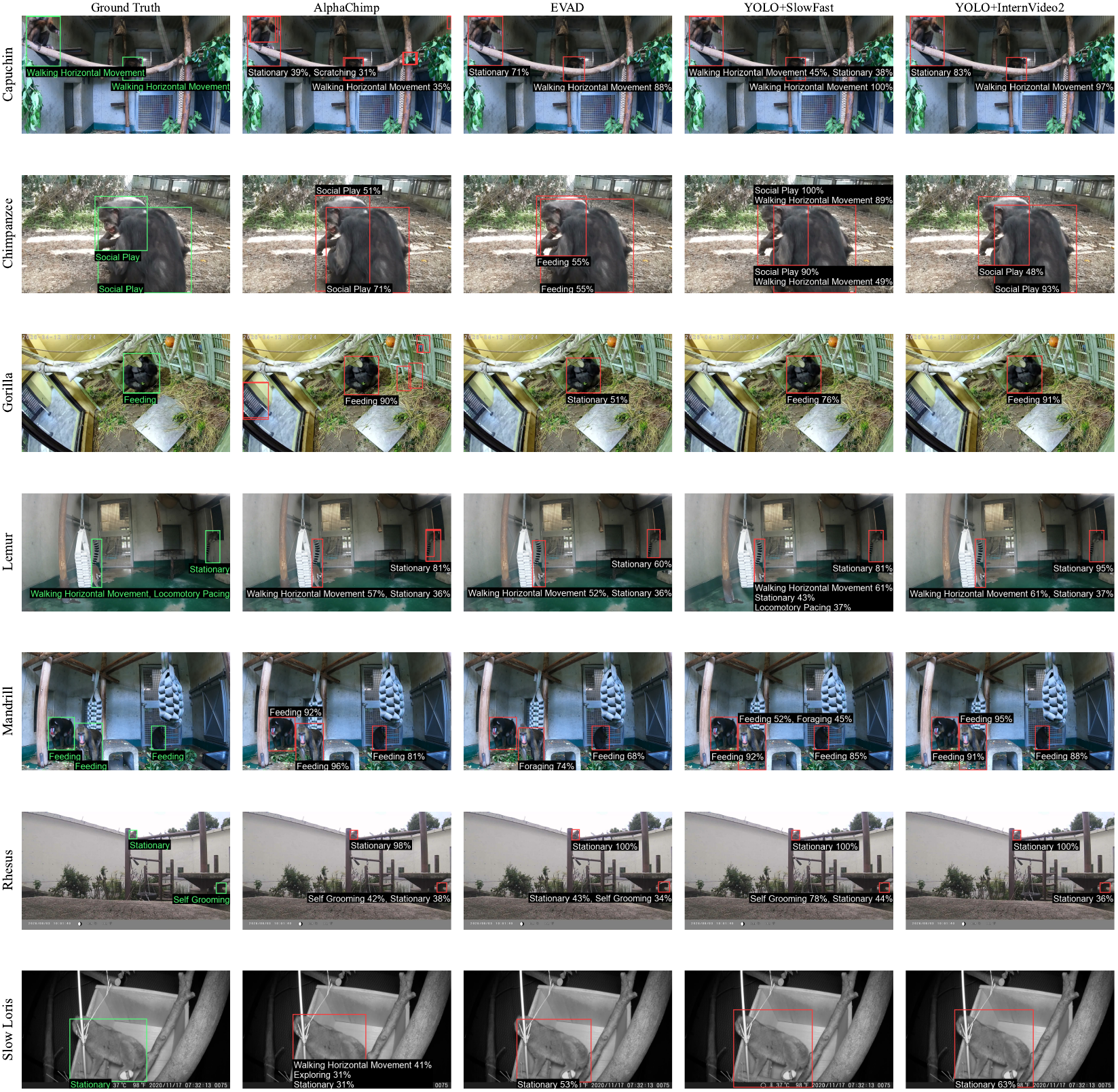}
    \caption{\textbf{Qualitative spatiotemporal behavior
    detection results across seven primate species.}
    Each row corresponds to a species, and each column
    presents ground-truth annotations or predictions
    from one of four models.
    Green bounding boxes indicate ground-truth annotations,
    while red boxes indicate model predictions.
    Predicted behavior labels are accompanied by their
    confidence scores.}
    \label{fig:action_all}
\end{figure*}

Figure~\ref{fig:action_all} presents qualitative
spatiotemporal behavior detection results across
all seven primate species. We compare AlphaChimp,
EVAD, YOLO26s + SlowFast, and YOLO26s + InternVideo2
on the same test frame for each species.
The visualization illustrates differences in
individual localization and multi-label behavior
predictions across models.

